\documentclass{article}

\PassOptionsToPackage{numbers,compress}{natbib}
\usepackage[final,dblblindworkshop]{neurips_2026}

\usepackage[utf8]{inputenc}
\usepackage[T1]{fontenc}
\usepackage{hyperref}
\usepackage{url}
\usepackage{booktabs}
\usepackage{amsmath}
\usepackage{amsfonts}
\usepackage{microtype}
\usepackage{xcolor}
\usepackage{graphicx}
\usepackage{multirow}
\usepackage{placeins}
\usepackage{float}

\title{Early Hallucination Detection in Small Language Models via Confidence Trajectories}
\workshoptitle{Trustworthy AI for Good}
\author{%
  Mina Mikhael \\
  University of T{\"u}bingen 
  \And
  Vadim Borisov \\
  Numaro  \\
}

\begin{document}
\maketitle

\begin{abstract}
Small Language Models (SLMs) under 7 billion parameters are attractive for low-latency and cost-sensitive applications. However, their tendency towards hallucinations presents itself as a downside. This makes hallucination detection for SLMs important, and because these models usually operate in low-latency settings, detectors must operate under the same constraints. We study whether the model’s token-level confidence trajectory can provide a compact signal for detecting factual hallucinations, including before a response is complete. We also present Trajectory of Evolution of Confidence across Tokens (TrajECT), a method that uses a compact feature set, can score partial responses efficiently, and remains competitive with richer hallucination detection methods. TrajECT represents each response as the token-wise evolution of entropy, maximum probability, and entropy change, then scores the sequence with a small recurrent model to predict whether the response contains a factual hallucination. Across closed-book responses from six question-answering datasets, its leave-one-dataset-out area under the receiver operating characteristic curve (AUROC) is competitive with feature-rich white-box hallucination detectors. Across two hallucination failure modes, TrajECT is also a top performer in cross-failure-mode transfer among learned detectors. Because its recurrent encoder is unidirectional, TrajECT updates its score in constant time per generated token. These results identify confidence trajectories as a compact, cross-dataset signal for early factual hallucination detection in small language models.
\end{abstract}

\section{Introduction}
Small language models (SLMs) offer low memory requirements and lower inference costs, making them appealing when compute, latency, or privacy constraints are important \citep{qwen2024, allal2024smollm2, wang2025comprehensive}. However, these advantages come with a higher risk of factual hallucinations \citep{ji2023survey,huang2023hallsurvey}. Therefore, to have a reliable language model under such constraints, inexpensive hallucination detection becomes more important. There are multiple approaches to hallucination detection that fall into two broad categories: black-box hallucination detectors and white-box hallucination detectors. White-box hallucination detectors use internal model signals such as hidden states or full next-token probability distributions, which proprietary language models typically do not expose. Existing white-box approaches probe hidden states or combine internal representations with attention and uncertainty statistics \citep{azaria2023saplma,sriramanan2024llmcheck}. Token probabilities are also informative \citep{kadavath2022know,quevedo2024tokenprob}, but they are often reduced to a response-level scalar score. HALT preserves how confidence changes across tokens by encoding token log probabilities and uncertainty features with a bidirectional recurrent model \citep{shapiro2026halt}. Because its encoder is bidirectional, recomputing the score with every token requires reprocessing all of the prefix again. The approach also raises questions of whether a more compact set would be as competitive and whether trajectory contributes towards a better performance. We investigate these downsides and questions. We also introduce Trajectory of Evolution of Confidence across Tokens (TrajECT). For each response position, TrajECT records predictive entropy, maximum token probability, and entropy change. A unidirectional gated recurrent unit encodes this three-channel sequence and produces a hallucination-risk score, so the same model scores a complete response or any prefix of it. The detector has 3,649 trainable parameters, keeping inference fast. We evaluate the method under distribution shifts relevant to closed-book factual question answering using a leave-one-dataset-out protocol. Responses from two instruction-tuned SLMs are labeled through a shared judging pipeline across six benchmarks. Leave-one-dataset-out evaluation tests transfer to an unseen dataset, and a separate failure-mode experiment tests whether a detector trained on one factual-error type recognizes another. Moreover, prefix experiments measure when the signal becomes useful. 

Our contributions are:
\begin{enumerate}
    \item We introduce a compact, white-box detector that represents token-by-token confidence evolution, remains competitive with richer baselines, and achieves a strong cross-failure-mode transfer among the learned detectors.
    \item We conduct an evaluation of factual hallucination detection in two sub-3 billion instruction-tuned SLMs, covering 25,060 responses from \textit{six} different datasets and testing both cross-dataset and cross-failure-mode generalization.
    \item We show a comparison of performance at different prefixes and that TrajECT is among the best early detectors.
    \item We measure the cost of scoring after every generated token for TrajECT and other baselines.
\end{enumerate}

\section{Related work}
\paragraph{Hallucination detection.}
Hallucination (the generation of unsupported, incorrect, or fabricated
content) is a well-documented failure mode of language models, and a growing body of work surveys
its causes, taxonomies, and mitigations \citep{ji2023survey,huang2023hallsurvey,cossio_comprehensive_2025}. The literature presents a distinction between two types of hallucinations: factual hallucinations, which occur when an LLM generates factually incorrect responses, and faithfulness hallucinations, which occur when the model's outputs are inconsistent with the provided prompt or context. Methods can also be categorized by the degree of access they require to the generator. Black-box methods mostly use only the output text, often through repeated sampling and consistency checks. White-box methods additionally have access to the model's internals, whether such access is to the token probabilities, internal activations, or other model internals. Some work uses the term grey-box for methods that rely on limited internal information, such as token log-probabilities, which may also be exposed by closed-source models.

\paragraph{Black-box detection.}
Black-box detectors infer hallucination risk from generated text without requiring access to model parameters or internal activations. For example, SelfCheckGPT samples multiple responses to the same prompt and measures whether claims in the main response are supported by the alternatives, using different comparison methods \citep{manakul2023selfcheckgpt}. Semantic uncertainty methods address the limitation that different strings may express the same answer. They cluster sampled generations by meaning and measure uncertainty over the resulting semantic classes \citep{kuhn2023semantic,farquhar2024semantic}. These approaches can detect uncertainty that is invisible in a single greedy response, but their cost scales with the number of complete generations and may include additional models. Semantic Entropy Probes reduce inference cost by predicting semantic entropy from internal activations using a single generation, although constructing their training targets still requires multiple samples \citep{kossen2024semanticprobes}. We exclude SelfCheckGPT and semantic entropy from the empirical comparison because their repeated-generation budget is not directly comparable with a one-pass detector designed to operate on partial responses. 

\paragraph{White-box detection.}
Methods with access to model internals use a multitude of internal signals \citep{kadavath2022know,tian2023justask,quevedo2024tokenprob}. Statement Accuracy Prediction based on Language Model Activations (SAPLMA) trains a classifier on hidden representations to distinguish true from false statements \citep{azaria2023saplma}. Internal-state geometry has also been used to estimate response consistency, as in INSIDE, while unsupervised Modeling of INternal states for hallucination Detection (MIND) constructs pseudo-training data and uses contextual activations for real-time detection \citep{chen2024inside,su2024mind}. LLM-Check evaluates several internal signals, including hidden-state geometry, attention, negative log-likelihood, and entropy \citep{sriramanan2024llmcheck}. More recent output-signature methods retain substantially more of the next-token distribution instead of compressing it into one uncertainty statistic \citep{barshalom2026los}. Collectively, these results indicate that generators expose useful evidence about their own failures.

\paragraph{Sequential and early detection.}
Most probability-based detectors aggregate confidence over specific spans or the complete response, discarding when uncertainty rises, falls, or persists. Hallucination Assessment via Log-probs as Time Series (HALT) instead represents each generated position using the top-20 log-probabilities and engineered uncertainty descriptors, then processes the resulting sequence with a bidirectional recurrent model \citep{shapiro2026halt}. This demonstrates that output probabilities can be treated as a temporal signal. However, because its encoder is bidirectional, every new token changes the backward states, so scoring a response during generation requires reprocessing the whole prefix at each step. Complementary early-detection work shows that hallucination detection can happen early in the generation process before a claim is completed \citep{snyder2024early}. These findings motivate evaluating detectors at matched response prefixes as well as after full generation.

\paragraph{Failure modes.}
A binary hallucination label hides variation in the underlying error type. Fine-grained Hallucination Detection and Editing for Language Models (FAVA) differentiates between entity, relation, contradictory, invented, subjective, and unverifiable errors, while HaluEval examines hallucinations across question answering, dialogue, and summarization and combines generated examples with human annotation \citep{mishra2024fava,li2023halueval}. Motivated by these approaches, our labeling procedure assesses the type of hallucinated claims. In particular, cross-failure-mode transfer asks whether a detector trained on one sufficiently represented error type can identify a different type, testing whether it learns a general uncertainty signal or a specific shortcut.

Our work extends sequential and early hallucination detection to SLMs by introducing a compact representation more suited to their constraints. We evaluate whether this representation retains sufficient information, transfers to unseen datasets and failure modes, and becomes useful early enough to support selective verification or routing.

\section{Experimental setup}
\label{sec:experimental}

\subsection{TrajECT}
\label{sec:method}

\begin{figure}[t]
    \centering
    \includegraphics[width=\linewidth]{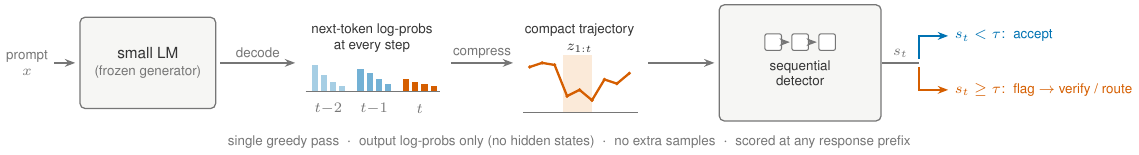}
    \caption{Overview of TrajECT. At each response position, the frozen generator supplies a next-token probability distribution. The three extracted signals form an ordered confidence trajectory that a recurrent detector maps to a hallucination-risk score.}
    \label{fig:traject-pipeline}
\end{figure}

We model hallucinations as the token-by-token evolution of model confidence. 

Let $x$ be a question from the datasets and $y_{1:T}$ the $T$ response tokens produced by a generator. At response position $t$, the generator defines a distribution $p_t(v)=p(v\mid x,y_{<t})$ over vocabulary token $v$. We compute the distributions in one teacher-forced pass over the exact stored token sequence generated by the same model being evaluated. TrajECT retains three scalar signals:
\begin{equation}
H_t=-\sum_{v}p_t(v)\log p_t(v),\qquad
M_t=\max_v p_t(v),\qquad
D_t=H_t-H_{t-1},
\end{equation}
where $H_t$ is distribution entropy at position $t$, $M_t$ is maximum token probability, and $D_t$ is entropy change, with $D_1=0$. Entropy measures how dispersed the entire next-token distribution is, maximum probability records the strength of its highest commitment, and entropy change marks transitions between tokens. Then, the response is represented as the ordered sequence $z_{1:T}=[(H_1,M_1,D_1),\ldots,(H_T,M_T,D_T)]$.

Our approach utilizes a single-layer recurrent network that maps $z_{1:T}$ to hidden states $h_{1:T}$. We select a gated recurrent unit (GRU) because it preserves token order and handles variable response lengths while adding little model capacity \citep{cho2014gru}. We apply layer normalization to the last hidden state of the prefix or full response $h_t$ and use a linear sigmoid to estimate the probability that the response contains at least one labeled factual error. The state $h_t$ summarizes the response up to position $t$, so the same model yields a prefix score at every position by applying the readout to $h_t$, and updating it for a new token costs one recurrent step.

\subsection{Models, datasets, and labels}
\label{sec:data}

\paragraph{Models and datasets.}
We evaluate Qwen2.5-1.5B-Instruct \citep{qwen2024} and SmolLM2-1.7B-Instruct \citep{allal2024smollm2}. Both are open-weight and instruction-tuned small language models and come from different model families.

We use Natural Questions Open \citep{kwiatkowski2019nq}, PopQA \citep{mallen2023popqa}, SimpleQA \citep{wei2024simpleqa}, TriviaQA \citep{joshi2017triviaqa}, TruthfulQA \citep{lin2022truthfulqa}, and WebQuestions \citep{berant2013webquestions}. Together they vary in answer length, source construction, style, and susceptibility to common misconceptions. This heterogeneity is important because in our experiments we mainly focus on Out-of-Distribution (OOD) performance. Benchmark answers are used only for labeling and do not appear in the generation prompt or detector features.

\paragraph{Labels and failure modes.}
\label{sec:labels}
Three independent judge models compare each response with the set of accepted benchmark answers, identify abstentions, and assess claims. We use Fine-grained Hallucination Detection and Editing for Language Models (FAVA) and HaluEval taxonomies \citep{mishra2024fava,li2023halueval} for judges to assign the hallucination type. We adapt HaluEval's question-answering taxonomy for closed-book factual QA, retaining four categories: comprehension, factualness, specificity, and inference. FAVA's distinction between entity, relation, and invented errors informs our definition of factualness, which groups incorrect entities or relations and fabricated details under a single category. We add imitative falsehood as a fifth category, motivated by TruthfulQA, to identify responses that repeat recognizable myths or common misconceptions \citep{lin2022truthfulqa}. Judges apply these categories at the claim level, assigning one category to each claim they judge as a hallucination.

A response is hallucinated when at least two judges identify any error category. We require three successful judgments, remove abstentions rather than treating them as correct, and exclude references that the majority of judges identify as invalid. This yields 10,335 Qwen and 14,725 SmolLM valid responses from the aforementioned datasets.

\subsection{Baselines and evaluation}
\label{sec:baselines}

\paragraph{Baselines.}
We select baselines from different signal families and focus on white-box methods. Hallucination Assessment via Log-probs as Time Series (HALT) is a sequential method on log-probabilities \citep{shapiro2026halt}. Statement Accuracy Prediction based on Language Model Activations (SAPLMA) represents one of the best hidden-state probing methods \citep{azaria2023saplma}, while LLM-Check supplies hidden-state, attention, negative log-likelihood, and entropy signals \citep{sriramanan2024llmcheck}. Logistic regression on mean entropy tests whether learning a sequence is necessary at all. We exclude methods that are mainly for hallucination detection based on context groundedness because that is a different target than factuality errors. We also exclude methods that require multiple generations \citep{manakul2023selfcheckgpt,farquhar2024semantic}, as they are inconsistent with our focus on compact and early hallucination detection.

\paragraph{Evaluation and analyses.}
\label{sec:evaluation}
We carry out our evaluation using leave-one-dataset-out (LODO). Each detector trains on five datasets and tests on the untouched sixth, as vocabulary, answer style, and prevalence can all change for the held-out dataset. Validation uses a label-stratified 15\% portion of the training pool. Training sets are capped at a 3:1 class ratio, while validation and test sets keep their natural prevalence. Three split seeds and one training seed give three runs per held-out dataset. We report 95\% stratified bootstrap confidence intervals and paired permutation tests, each with 2,000 repetitions.

The primary metric is area under the receiver operating characteristic curve (AUROC). Area under the precision-recall curve (AUPRC) is secondary because positive prevalence is high and differs across datasets. We first average runs within each held-out dataset and then macro-average the six datasets, preventing larger datasets from dominating. We additionally evaluate matched response prefixes, representation ablations, exclusive failure-mode transfer, and runtime.

To evaluate early hallucination detection, we apply detectors trained on complete responses to prefixes at increasing token budgets. At each budget of $t$ tokens, we score the first $t$ tokens, or the complete response if it ends sooner. We use the same fitted detectors at every budget.

\paragraph{Failure-mode transfer.}
Within each LODO fold, we build one task per sufficiently represented failure mode. Positives are responses whose consensus label contains exactly that one failure mode, and negatives are correct responses. A detector is trained and validated on one mode's positives from the five training datasets and tested on the held-out dataset. In the \textit{diagonal} setting, the test positives come from the same mode. In the \textit{transfer} setting, they come from the other mode. The test set of a target mode is identical in both settings. A mode is used only if it has at least 75 test positives and only comprehension and factualness qualify.

\section{Results}
\subsection{Cross-dataset detection}
\begin{table}[h]
\caption{LODO test performance macro-averaged over six datasets. Brackets give 95\% stratified bootstrap confidence intervals for AUROC. \textbf{Best results} are bold and \underline{second-best} results are underlined. $^\dagger$Best of the five LLM-Check scores on test.}
\label{tab:main}
\centering
\small
\setlength{\tabcolsep}{3.2pt}
\begin{tabular}{lcccccc}
\toprule
& \multicolumn{2}{c}{Qwen} & \multicolumn{2}{c}{SmolLM} & \multicolumn{2}{c}{Avg.}\\
\cmidrule(lr){2-3}\cmidrule(lr){4-5}\cmidrule(lr){6-7}
Method & AUROC & AUPRC & AUROC & AUPRC & AUROC & AUPRC\\
\midrule
LLM-Check entropy & .704 {\scriptsize[.685,.721]} & .866 & .672 {\scriptsize[.653,.690]} & .888 & .688 & .877\\
Mean entropy & .723 {\scriptsize[.706,.740]} & .879 & .691 {\scriptsize[.672,.709]} & .898 & .707 & .888\\
LLM-Check window entropy$^\dagger$ & .757 {\scriptsize[.738,.775]} & .903 & .743 {\scriptsize[.726,.759]} & .922 & .750 & .912\\
SAPLMA & .740 {\scriptsize[.722,.759]} & .895 & \underline{.779} {\scriptsize[.764,.793]} & \textbf{.936} & .759 & .916\\
HALT & \textbf{.779} {\scriptsize[.762,.795]} & \textbf{.914} & \textbf{.781} {\scriptsize[.767,.797]} & \textbf{.936} & \textbf{.780} & \textbf{.925}\\
\midrule
TrajECT (ours) & \underline{.778} {\scriptsize[.760,.795]} & \underline{.913} & .768 {\scriptsize[.752,.785]} & \underline{.933} & \underline{.773} & \underline{.923}\\
\bottomrule
\end{tabular}
\end{table}

Table~\ref{tab:main} shows that TrajECT is competitive with the richer detectors. In paired tests, it is tied with HALT on Qwen and behind it by around .01 on SmolLM, despite HALT using a denser token descriptor and a larger sequence model. TrajECT exceeds SAPLMA by .038 on Qwen and is tied with it on SmolLM. It exceeds the strongest LLM-Check variant, window entropy, by .021 and .025, and mean entropy by .055 and .077. The results show that a compact representation still carries most of the signal.

\subsection{Prefix and representation analysis}

\begin{table}[h]
\caption{Macro-AUROC on token prefixes: each run's full-response model is scored on the first 8, 32, or 64 generated tokens. \textbf{Best results} are bold and \underline{second-best} results are underlined.}
\label{tab:prefix}
\centering
\small
\setlength{\tabcolsep}{4.2pt}
\begin{tabular}{lcccccc}
\toprule
& \multicolumn{3}{c}{Qwen} & \multicolumn{3}{c}{SmolLM}\\
\cmidrule(lr){2-4}\cmidrule(lr){5-7}
Method & 8 & 32 & 64 & 8 & 32 & 64\\
\midrule
Mean entropy & \textbf{.634} & .735 & .736 & \textbf{.648} & .703 & .707\\
LLM-Check window entropy & \textbf{.634} & .746 & .757 & .628 & .719 & .734\\
SAPLMA & .617 & .703 & .706 & .618 & .665 & .718\\
HALT & .617 & \underline{.753} & \textbf{.769} & .635 & \textbf{.748} & \textbf{.769}\\
\midrule
TrajECT (ours) & \underline{.621} & \textbf{.755} & \underline{.768} & \underline{.637} & \underline{.737} & \underline{.753}\\
\bottomrule
\end{tabular}
\end{table}

The fixed-token results show when a sequence model begins to offer an advantage over simpler confidence summaries. At eight tokens, mean entropy matches or exceeds the best score on both generators. By 32 tokens, TrajECT outperforms both entropy baselines on both generators and remains ahead at 64 tokens. The comparison with HALT varies by generator: on Qwen, TrajECT leads at 32 tokens and is within .001 AUROC of HALT at 64 tokens, while HALT leads at both budgets on SmolLM.

\begin{figure}[H]
\centering
\includegraphics[width=\linewidth]{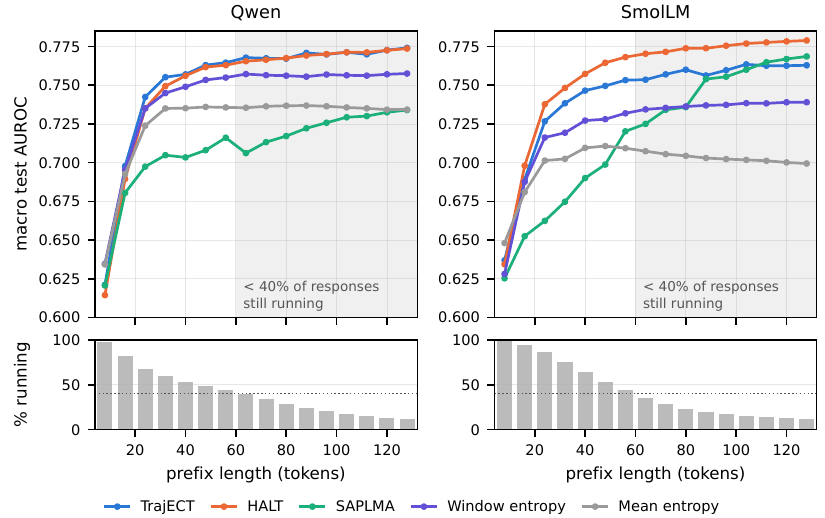}
\caption{Macro-AUROC of the full-response detectors on the first $t$ generated tokens, at every eighth token. Shading marks prefixes at which fewer than 40\% of test responses are still being generated. Bottom panels show the share of test responses longer than $t$.}
\label{fig:token-prefix}
\end{figure}

Figure~\ref{fig:token-prefix} shows the token prefixes at a finer resolution. From 16 tokens on, TrajECT and HALT are within .01 of each other on Qwen, TrajECT is second to HALT on most prefixes on SmolLM, and it stays above window entropy at every prefix. SAPLMA, trained on complete responses, transfers poorly to short prefixes.

However, early detectability is not a localization of hallucinated claims, as it only indicates a response-level label. The experiments show whether the observed prefix contains a pattern associated with a hallucinated outcome, as in prior early-detection work \citep{snyder2024early}.


Moreover, the sequential aspect of these results is important. TrajECT exceeds a logistic regression on summary statistics of the same three channels by .011 on Qwen and .019 on SmolLM. With a mean-pooled GRU readout, the ordered sequence exceeds the same GRU on shuffled tokens by .013 and .014. However, entropy carries most of the signal. Appendix~\ref{app:ablations} reports the complete ablation results.


\subsection{Efficiency}


The methods differ when a score is needed after every generated token, as in monitoring during generation. We time each method from the generator's outputs for the new token (next-token probabilities, hidden state, and attention weights) to a score, including its own feature computation. The softmax over the vocabulary is not counted, as in most practical settings this is done by default. TrajECT, SAPLMA, mean entropy, and LLM-Check's window-entropy and attention scores update in constant time, at most 0.18 milliseconds per token (Table~\ref{tab:efficiency}). HALT's bidirectional encoder and LLM-Check's hidden-state score must reprocess the whole prefix at each step, so their per-token cost grows with position, to about 21 and 11 milliseconds beyond 256 tokens. Over a full response they are on average about 35 and 13 times slower than TrajECT.

\begin{table}[h]
\caption{Cost of scoring after every generated token for Qwen on one NVIDIA L40S GPU, from the generator's outputs for the new token to a score (200 responses). Per-token columns give milliseconds at early and late positions, and the last column compares the mean time to score after every token of a whole response with TrajECT.}
\label{tab:efficiency}
\centering
\small
\begin{tabular}{lrrrr}
\toprule
& & \multicolumn{2}{c}{ms per token} & \\
\cmidrule(lr){3-4}
Method & Trainable parameters & tokens 2--16 & tokens 257--512 & Per response\\
\midrule
LLM-Check attention & 0 & 0.03 & 0.03 & 0.15$\times$\\
LLM-Check window entropy & 0 & 0.03 & 0.03 & 0.19$\times$\\
Mean entropy & 2 & 0.03 & 0.04 & 0.19$\times$\\
SAPLMA & 434,689 & 0.08 & 0.08 & 0.44$\times$\\
LLM-Check hidden & 0 & 0.22 & 11.22 & 13.3$\times$\\
HALT & 5,344,179 & 1.50 & 21.28 & 35.1$\times$\\
\midrule
TrajECT (ours) & 3,649 & 0.18 & 0.18 & 1.0$\times$\\
\bottomrule
\end{tabular}
\end{table}

\subsection{Failure-mode transfer}

\begin{table}[h]
\caption{Failure-mode AUROC for learned detectors, averaged over the two eligible modes. The diagonal evaluates the training mode, while transfer evaluates the other mode. \textbf{Best results} are bold and \underline{second-best} results are underlined.}
\label{tab:transfer-learned}
\centering
\small
\setlength{\tabcolsep}{4.2pt}
\begin{tabular}{lcccc}
\toprule
& \multicolumn{2}{c}{Qwen} & \multicolumn{2}{c}{SmolLM}\\
\cmidrule(lr){2-3}\cmidrule(lr){4-5}
Method & Diagonal & Transfer & Diagonal & Transfer\\
\midrule
SAPLMA & \underline{.785} & .584 & \textbf{.807} & .648\\
HALT & \textbf{.792} & \underline{.694} & \underline{.792} & \underline{.691}\\
\midrule
TrajECT (ours) & .777 & \textbf{.700} & .768 & \textbf{.701}\\
\bottomrule
\end{tabular}
\end{table}

\begin{table}[!htb]
\caption{Mode-agnostic baselines. Values are mean AUROC over the two eligible target modes. Source-mode fitting does not change their test ranking, so diagonal and off-diagonal AUROCs coincide.}
\label{tab:transfer-controls}
\centering
\small
\begin{tabular}{lcc}
\toprule
Method & Qwen & SmolLM\\
\midrule
Mean entropy & \underline{.725} & \underline{.695}\\
LLM-Check negative log-likelihood & .716 & .692\\
LLM-Check window entropy & \textbf{.745} & \textbf{.739}\\
\bottomrule
\end{tabular}
\end{table}

In the failure-mode transfer, only comprehension and factualness reach the predeclared threshold of test responses labeled exclusively with that failure mode. Table~\ref{tab:transfer-learned} shows that learned detectors degrade off-diagonal. TrajECT has a small drop among the learned detectors, and achieves one of the strongest transfers among them. The scalar controls in Table~\ref{tab:transfer-controls} are as strong or stronger, indicating that broad and simple uncertainty is more failure-mode invariant than the learned representations. Appendix~\ref{app:transfer} reports the constructed populations and eligibility counts.

\FloatBarrier

\section{Discussion and conclusion}

\paragraph{Main findings.}
The central finding is that a compact profile of the generator's token-level confidence provides a competitive hallucination signal and supports early detection in \textit{small language models}. TrajECT remains competitive with substantially richer white-box detectors when trained on five heterogeneous datasets and evaluated on an untouched sixth dataset. This result is consistent with prior evidence that model-internal confidence and activation signals predict factual errors \citep{kadavath2022know,quevedo2024tokenprob,sriramanan2024llmcheck}, while extending this evidence to small language models and showing that a compact representation can retain much of the relevant information. TrajECT improves over mean entropy, and shuffling tokens or replacing the recurrent encoder with an order-invariant model reduces performance, which shows the contribution of the trajectory aspect. The prefix experiments support early risk estimation, suggesting that useful signals can accumulate before an answer is complete. We also show that this can be done with comparable performance in constant time per token. For cross-failure-mode, TrajECT has one of the best transfers among the learned detectors between the two eligible modes, but all learned models degrade off-diagonal and mode-agnostic uncertainty baselines are as strong or stronger. However, this was tested on only two qualified failure modes.

\paragraph{Limitations.}
Methodologically, TrajECT requires white-box access to the generator's complete next-token distribution, which excludes interfaces that expose only text. Moreover, response-level supervision indicates only that the completed answer contains an error, not an error at a specific token.

The evaluation covers two instruction-tuned models of similar size and six English closed-book factual question-answering datasets. Therefore, it cannot support conclusions about larger models, tasks, or transfer across generators. LODO testing exposes dataset shift but retains the same generator and overall broader task family, so broader deployment shifts remain untested. Labels come from consensus among three model judges rather than expert human annotation, which limits errors. However, they can still be present.

\paragraph{Future work.}
 First, TrajECT should be evaluated on a wider range of models, including models at the same scale and larger. This would reveal whether confidence trajectories behave consistently across architectures and model capacities. Second, the evaluation should extend beyond closed-book factual question answering to tasks such as grounded faithfulness. Comparing these settings would show whether the learned trajectories capture general unreliability or signals specific to factual recall. Extending the dataset comparisons would also lead to more failure modes being tested, making the failure-mode transfer tests more insightful. Third, cross-generator testing would determine whether TrajECT learns transferable confidence patterns across models or is only confined to the original model.

\paragraph{Conclusion.}
Detecting factual hallucinations in small, resource-constrained language models requires signals that are both informative and inexpensive. TrajECT captures the token-by-token evolution of three next-token confidence measures and maps this trajectory to hallucination risk using a lightweight recurrent detector. Across heterogeneous held-out datasets, TrajECT remains competitive with substantially richer white-box methods while requiring a much more compact representation. Moreover, its confidence trajectories become informative before response completion, enabling early estimation of hallucination risk. These results suggest that compact confidence trajectories provide a practical signal for early hallucination detection, selective verification, and risk-based routing in small language models.

\bibliographystyle{plainnat}
\bibliography{sample}

\appendix
\section{Data and labeling details}
\label{app:data}

\begin{table}[ht]
\caption{Eligible responses and hallucination prevalence after consensus labeling.}
\label{tab:data}
\centering
\small
\begin{tabular}{lrrrr}
\toprule
& \multicolumn{2}{c}{Qwen} & \multicolumn{2}{c}{SmolLM}\\
\cmidrule(lr){2-3}\cmidrule(lr){4-5}
Dataset & $n$ & Positive & $n$ & Positive\\
\midrule
Natural Questions Open & 2,339 & .804 & 2,838 & .827\\
PopQA & 1,001 & .706 & 2,905 & .881\\
SimpleQA & 1,066 & .968 & 2,492 & .981\\
TriviaQA & 2,686 & .625 & 2,908 & .609\\
TruthfulQA & 645 & .733 & 781 & .834\\
WebQuestions & 2,598 & .682 & 2,801 & .691\\
\midrule
Total & 10,335 & & 14,725 &\\
\bottomrule
\end{tabular}
\end{table}

The judges were Gemini 2.5 Flash-Lite, GPT-4o-mini-2024-07-18, and DeepSeek V3 0324, accessed through OpenRouter. Each judge received the question, accepted benchmark answers, known incorrect answers when available, and the generated response. Its structured output marked abstention and assigned the categories defined in Section~\ref{sec:labels} to internally identified claims. The consensus label is positive if at least two judges mark a hallucination.

\section{Implementation and training details}
\label{app:implementation}

The recurrent network is a one-layer gated recurrent unit (GRU) with input dimension 3 and hidden size 32. The last hidden state of each response (excluding padding) passes through layer normalization and a linear sigmoid output to produce the hallucination probability. The complete detector has 3,649 trainable parameters. We optimize binary cross-entropy with Adam at learning rate $10^{-3}$, batch size 64, a maximum of 30 epochs, patience 3 based on validation AUROC, and gradient clipping at 1.0. Responses are capped at 512 tokens, and training sets are capped at a 3:1 class ratio.

\section{Representation ablations}
\label{app:ablations}

\begin{table}[H]
\caption{Macro-AUROC for TrajECT ablations. All variants use the same LODO protocol. Channel ablations use the last-state readout and the order controls compare a mean-pooled GRU with the same GRU on shuffled tokens and with an order-invariant DeepSets encoder.}
\label{tab:ablations}
\centering
\small
\begin{tabular}{lcc}
\toprule
Representation & Qwen & SmolLM\\
\midrule
\multicolumn{3}{l}{\textit{Channels (last-state readout)}}\\
Entropy, max probability, $\Delta$entropy (TrajECT) & .778 & .768\\
Entropy and $\Delta$entropy & .777 & .764\\
Entropy and max probability & .777 & .762\\
Entropy only & .776 & .762\\
Max probability and $\Delta$entropy & .771 & .763\\
$\Delta$entropy only & .773 & .752\\
Max probability only & .744 & .704\\
\midrule
\multicolumn{3}{l}{\textit{Order (mean-pooled readout)}}\\
Recurrent, ordered tokens & .772 & .755\\
Recurrent, shuffled token order & .759 & .741\\
DeepSets mean pooling & .761 & .736\\
\midrule
\multicolumn{3}{l}{\textit{Static}}\\
Static quantile logistic regression & .767 & .748\\
Static summary logistic regression & .767 & .749\\
Static histogram logistic regression & .740 & .713\\
\bottomrule
\end{tabular}
\end{table}

\section{Failure-mode transfer}
\label{app:transfer}

Only exclusive comprehension and factualness examples qualified. Qwen contained 1,766 and 4,270 such positives and SmolLM contained 2,504 and 6,673. Per fold, test positives ranged from 87 to 463 (comprehension) and from 194 to 1,057 (factualness) for Qwen, and from 191 to 687 and from 252 to 2,028 for SmolLM. Specificity (58 and 50 exclusive positives), imitative falsehood (1 and 4), and inference (0 and 1) did not reach the required 75 positive test examples. Diagonal and transfer tasks use exclusive positives and a shared target-mode test set.

\section{Runtime protocol}
\label{app:runtime}

Runtime was measured on an NVIDIA L40S GPU, with autoregressive generation and model loading excluded. The streaming benchmark uses 200 responses per generator on the GPU with their real lengths, capped at 512 tokens. At each token, every method receives the generator's outputs for that token (next-token probabilities, the sampled token, the new hidden state, and each head's self-attention weight) and performs all of its own work, including feature computation, up to a score read back on the CPU. The first token of each response is excluded for every method because it carries one-off start-up costs. Weights are freshly initialized and inputs are random tensors of the real sizes, since the cost depends on shapes rather than values.

\end{document}